\documentclass[10pt,letterpaper,journal]{IEEEtran}
\ifdefined\pdfminorversion\pdfminorversion=7\relax\fi
\usepackage{amsmath,amsfonts}
\usepackage{array}
\usepackage{textcomp}
\usepackage{stfloats}
\usepackage{placeins}
\usepackage{url}
\usepackage{graphicx}
\usepackage{cite}
\usepackage{booktabs}
\usepackage{makecell}
\usepackage{pifont}
\usepackage{xcolor}
\usepackage[colorlinks=true,allcolors=black,citecolor=blue]{hyperref}
\hypersetup{
  pdftitle={ViT4CD: A Simple Baseline for Change Detection with Frozen Vision Transformers},
  pdfauthor={Tingfeng Xian, Wenlve Zhou, Zhiheng Zhou},
  pdfsubject={Bi-temporal change detection in remote sensing and street scenes},
  pdfkeywords={change detection, vision transformers, image-conditioned modulation},
  bookmarksnumbered=true
}
\IfFileExists{latexml.sty}{\usepackage{latexml}}{\newif\iflatexml}
\begin{document}

\title{ViT4CD: A Simple Baseline for Change Detection with Frozen Vision Transformers}

\newcommand{\vitcdfunding}{This work was supported by the National Key Research and Development Program of China (2024YFE0105400), the National Natural Science Foundation of China (32572189), Guangdong Basic and Applied Basic Research Foundation (2024A1515140111, 2026A1515011831, 2026A1515010362), Gansu Provincial Joint Scientific Research Fund Project (26JRRA1217), and Anhui Province Key Laboratory of Intelligent Building and Building Energy Saving (IBES2025KF06ZD, IBES2025KF14).}

\iflatexml
\author{Tingfeng Xian%
\IEEEauthorblockA{\textit{Equal contribution}\\
School of Electronic and Information Engineering\\
South China University of Technology\\
Guangzhou 510641, China\\
tingfengxian21@163.com}
\and Wenlve Zhou%
\IEEEauthorblockA{\textit{Equal contribution, project leader}\\
School of Computer Science and Artificial Intelligence\\
Foshan University\\
Foshan 528000, China\\
zhouwenlue@fosu.edu.cn}
\and Zhiheng Zhou%
\IEEEauthorblockA{\textit{Corresponding author}\\
School of Electronic and Information Engineering\\
South China University of Technology\\
Guangzhou 510641, China\\
zhouzh@scut.edu.cn}}
\else
\author{Tingfeng Xian\textsuperscript{*}, Wenlve Zhou\textsuperscript{*\textdagger}, and Zhiheng Zhou\textsuperscript{\ding{41}}%
\thanks{\textsuperscript{*}Equal contribution. \textsuperscript{\textdagger}Project leader. \textsuperscript{\ding{41}}Corresponding author.\newline
Tingfeng Xian and Zhiheng Zhou are with the School of Electronic and Information Engineering, South China University of Technology, Guangzhou 510641, China (e-mail: \mbox{tingfengxian21@163.com}, \mbox{zhouzh@scut.edu.cn}).\newline
Wenlve Zhou is with the School of Computer Science and Artificial Intelligence, Foshan University, Foshan 528000, China (e-mail: \mbox{zhouwenlue@fosu.edu.cn}).\newline
\vitcdfunding}}
\fi

\markboth{}{}

\maketitle

\begin{abstract}
\spaceskip=0.24em plus 0.12em minus 0.09em
Bi-temporal change detection (CD) localizes changes between two images of the same scene acquired at different times. Applications include urban growth monitoring and robotic navigation. Many supervised CD methods jointly train image encoders and specialized modules for cross-temporal interaction. We find that a strong pretrained vision transformer (ViT) can simplify both task-specific feature learning and cross-temporal modeling while maintaining high accuracy. Building on this finding, we propose ViT4CD, a simple yet effective CD baseline. For task-specific feature learning, ViT4CD freezes a shared plain ViT and adapts its features through image-conditioned modulation learned from change annotations. Features from different depths form a multiscale pyramid for each image. A lightweight condition encoder extracts image-specific cues. At each scale, a residual head refines these cues to generate gains and biases that rescale and shift the ViT features. For cross-temporal modeling, ViT4CD concatenates the two modulated feature maps with their absolute difference and applies just two convolutional layers. A compact feature pyramid decoder combines multiscale responses to predict a binary change mask. With only 3.47 million trainable parameters, ViT4CD-B achieves F1 scores of 92.33\%, 84.64\%, 95.28\%, 83.82\%, and 79.50\% on LEVIR-CD, SYSU-CD, WHU-CD, VL-CMU-CD, and PSCD, respectively. The project repository is at \url{https://github.com/TingfengXian/ViT4CD}.
\end{abstract}

\section{Introduction}
\IEEEPARstart{C}{hange} detection (CD) identifies where a scene has changed by comparing images captured at different times. In remote sensing, it supports urban growth analysis \cite{he2024time}, environmental monitoring \cite{mcgregor2024multi}, and disaster damage assessment \cite{zheng2021building}. At street level, it supports map updates from repeated surveys \cite{alcantarilla2016street} and helps mobile robots adjust their routes around new obstacles \cite{yoon2026terdnet}.

\begin{figure}[!t]
    \centering
    \includegraphics[width=\columnwidth]{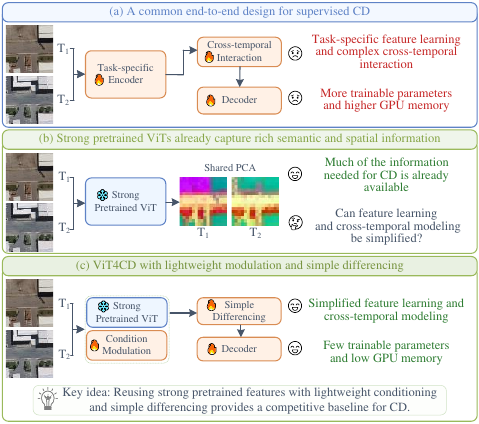}
    \caption{Motivation and design of ViT4CD. (a) End-to-end CD. (b) Frozen ViT features visualized with a shared principal component analysis (PCA) projection. (c) ViT4CD with image conditioning and simple differencing. Flames mark trainable modules and snowflakes mark frozen ones.}
    \label{fig:representation_overview}
\end{figure}

\begin{figure*}[!t]
    \centering
    \includegraphics[width=0.97\textwidth,trim=0 2bp 0 7bp,clip]{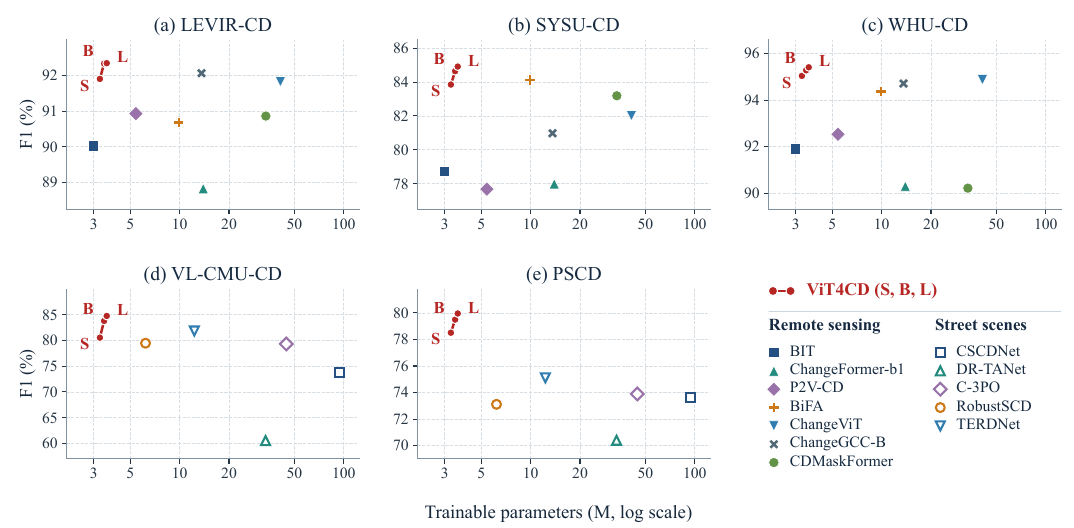}
    \caption{F1 versus the number of trainable parameters on (a) LEVIR-CD~\cite{chen2020spatial}, (b) SYSU-CD~\cite{shi2021deeply}, (c) WHU-CD~\cite{ji2018fully}, (d) VL-CMU-CD~\cite{alcantarilla2016street}, and (e) PSCD~\cite{sakurada2020weakly}. The red line connects ViT4CD-S, ViT4CD-B, and ViT4CD-L.}
    \label{fig:accuracy_efficiency}
\end{figure*}

Many supervised methods for bi-temporal CD focus on extracting features from each image and modeling interactions between the two sets of features. In remote sensing, task-specific modules incorporate fine spatial detail into semantic features \cite{zhu2024changevit} or align and fuse features across scales and acquisition times \cite{zhang2024bifa,yang2026changegcc}. In street scenes, dense correspondence estimation \cite{park2022dual} and cross-image attention \cite{lin2025robustscd} help relate regions observed from different viewpoints. In many end-to-end approaches, the image encoder is trained jointly with these task-specific modules, so change supervision shapes both the features extracted from each image and how they are compared across time. The recent success of Vision Transformers (ViTs) \cite{dosovitskiy2020image} suggests a potential paradigm shift: large-scale pretraining on massive natural-image corpora equips ViTs with universal visual priors that transfer effectively across diverse tasks with minimal architectural modifications \cite{he2022masked, simeoni2025dinov3, fang2023eva}.

In this work, we revisit a fundamental question: how much task-specific learning is necessary for bi-temporal CD when using a strong pretrained ViT backbone? Accurate change localization requires an understanding of the semantic content of each observation and its spatial distribution. Large-scale visual pretraining, whether through supervised learning on ImageNet~\cite{dosovitskiy2020image} or self-supervised learning such as DINO~\cite{caron2021emerging}, enables ViTs to extract semantically discriminative features that preserve spatial structure. We therefore hypothesize that these pretrained representations already provide much of the information needed for CD, potentially reducing the need for task-specific feature learning and complex cross-temporal interaction.

For task-specific feature learning, we explore freezing the pretrained ViT and adapting its features through lightweight image-conditioned modulation. Visual pretraining provides much of the semantic and spatial information needed for CD, while change annotations specify which visual differences matter for a given task~\cite{li2026caifnet}. For example, in building change detection, both new construction and seasonal variations in vegetation can produce substantial visual differences, yet only the former constitutes a change of interest. We therefore argue that task-specific feature learning remains important for CD, but need not involve full fine-tuning of the image encoder.

For cross-temporal modeling, we consider a simple comparison that retains both the features of the two observations and their absolute difference. Many CD methods employ dedicated modules to model cross-temporal feature interactions~\cite{xian2024stinet,yang2026changegcc,lin2025robustscd,xie2024mifnet}. When the features of each observation already encode what is present and where, a direct comparison may reveal what has changed. The feature difference indicates the extent of a discrepancy, while the original features provide the semantic context for interpreting it. This suggests that strong pretrained representations may reduce the need for elaborate cross-temporal interaction in CD.

Motivated by these observations, we propose \textit{ViT4CD}, a deliberately simple yet highly effective CD framework (Fig.~\ref{fig:representation_overview}). ViT4CD adopts an encoder--decoder architecture common in bi-temporal CD~\cite{yang2026changegcc,yoon2026terdnet,wang2026bssmamba}. A Siamese encoder~\cite{daudt2018fully} processes the two observations independently using a shared, frozen ViT. Building on the use of plain ViTs for dense prediction~\cite{li2022exploring}, we organize features from different transformer depths into a pyramid for each image. A lightweight condition encoder extracts multi-scale cues from each image. At each scale, a residual head refines these cues to produce the gains and biases that modulate the corresponding ViT features. A difference module concatenates the two modulated feature maps with their element-wise absolute difference and applies just two convolutional layers to produce a change response. A compact decoder based on a feature pyramid network (FPN)~\cite{lin2017feature} then aggregates these responses across scales to predict a pixel-level change mask.

The pipeline is concise, lightweight, and easy to implement. For example, with a frozen ViT-Base~\cite{dosovitskiy2020image} pretrained with DINOv3~\cite{simeoni2025dinov3}, ViT4CD-B has only 3.47 million trainable parameters, accounting for 3.89\% of its total parameters. On LEVIR-CD~\cite{chen2020spatial}, it requires only 3.53~GiB of peak GPU memory during training, yet achieves 92.33\% F1 and 85.75\% change-class intersection over union (IoU). Scaling the frozen ViT from Small to Large improves F1 on all five datasets while adding only 0.33 million trainable parameters (Fig.~\ref{fig:accuracy_efficiency}).

Our study indicates that the benefits of scaling pretrained ViTs can be realized in CD with a remarkably simple architecture. More importantly, it suggests that the necessity of sophisticated temporal interaction modules may have been overestimated, while the latent universality of pretrained ViT features has been underestimated. ViT4CD moves CD closer to the broader vision research trend of exploiting large pretrained backbones as immutable feature reservoirs and building simple task-specific architectures upon their representations. We hope that ViT4CD will serve as a simple and competitive baseline for future research on change detection with pretrained vision transformers.

We summarize our contributions as follows:

(1) We revisit the role of task-specific learning in bi-temporal CD. We find that the rich semantic and spatial representations of strong pretrained ViTs can substantially simplify both task-specific feature learning and cross-temporal modeling while enabling accurate change localization.

(2) We propose a lightweight image-conditioned modulation mechanism that learns from change masks defined over image pairs. It processes each image independently, predicting spatially varying gains and biases that rescale and shift frozen ViT features at each pyramid level.

(3) We present \textit{ViT4CD}, a simple yet effective CD architecture that combines image-conditioned ViT features with lightweight convolutional differencing and a standard FPN-style decoder. With only 3.47 million trainable parameters, ViT4CD-B achieves F1 scores of 92.33\%, 84.64\%, 95.28\%, 83.82\%, and 79.50\% on LEVIR-CD, SYSU-CD, WHU-CD, VL-CMU-CD, and PSCD, respectively.

\begin{figure*}[!t]
	\setlength{\abovecaptionskip}{0cm}
	\setlength{\belowcaptionskip}{-0.2cm}
	\centering
	\includegraphics[width=6.5in]{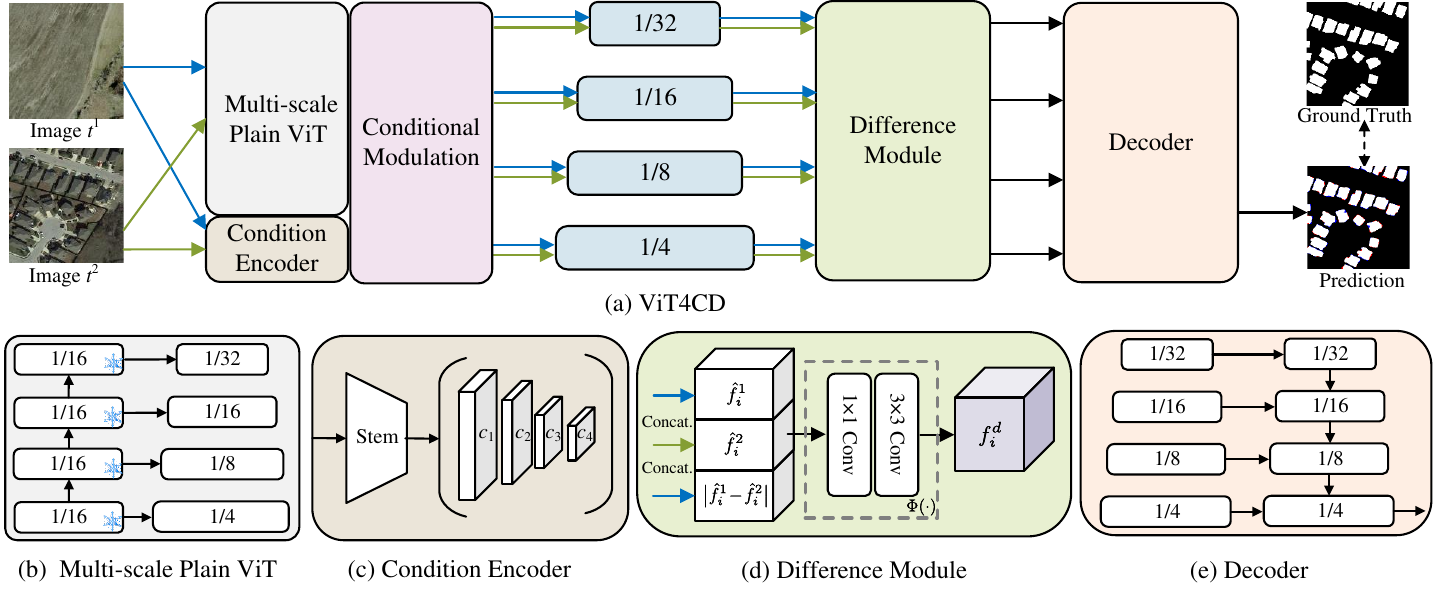}
	\caption{Overview of ViT4CD. (a) The two images are processed independently before cross-temporal comparison. (b) We construct a pyramid for each image from the outputs of four blocks of a shared frozen ViT. (c) A lightweight condition encoder extracts the cues used to modulate each image’s features. (d) At each scale, the difference module concatenates the two modulated feature maps with their element-wise absolute difference and applies two convolutions. (e) An FPN-style decoder combines the change responses across scales to predict a binary mask.}
	\label{pipeline}
\end{figure*}

\section{Related Work}
\subsection{Bi-temporal Change Detection}
Much of the work on bi-temporal CD has focused on extracting informative features from each image and modeling how these features relate across time~\cite{ying2024dshyfanet,sakurada2020weakly}. Early work on street scenes combined CNN features with superpixel segmentation to localize changes in image pairs \cite{sakurada2015street}. In remote sensing, Siamese CNNs used change supervision to learn a shared feature extractor for the two observations \cite{daudt2018fully}. Subsequent methods enriched semantic features with fine spatial detail \cite{zhu2024changevit} or used hierarchical encoders to represent changes at multiple scales \cite{bandara2022transformer,wang2024clafa}. More recent work on street scenes has shown that frozen pretrained encoders, including DINOv2~\cite{oquab2024dinov2} and SAM~\cite{kirillov2023segment}, can also provide features suitable for change localization \cite{lin2025robustscd,yoon2026terdnet}.

Beyond feature extraction, existing methods use direct comparison, feature interaction, or fusion to relate the two observations. In remote sensing, BIT models interactions among semantic tokens extracted from the two images \cite{chen2021remote}, while ChangeGCC aggregates features across scales within each image and then uses features from each time point to modulate those from the other \cite{yang2026changegcc}. In street scenes, a change in viewpoint can shift the image position of an unchanged object. This has motivated methods that attend to local neighborhoods across views \cite{chen2021drtanet} or jointly estimate dense correspondence and change \cite{park2022dual}. Explicit cross-image modeling also plays a central role in methods that use frozen encoders. RobustSCD relates DINOv2 features through full-image cross-attention \cite{lin2025robustscd}, while TERDNet constructs correlation volumes from SAM features to guide recurrent refinement of the change mask \cite{yoon2026terdnet}.

Taken together, these studies illustrate the importance of feature learning and cross-temporal modeling in bi-temporal CD. Many methods jointly optimize the image encoder and specialized cross-temporal modules, while recent approaches with frozen pretrained encoders often retain elaborate mechanisms for cross-temporal interaction. We investigate how far both aspects of CD can be simplified with a strong pretrained ViT. To this end, ViT4CD combines lightweight image-conditioned modulation of frozen ViT features with simple convolutional differencing.

\subsection{Vision Transformers for Dense Prediction}
ViTs learn transferable visual representations through large-scale supervised pretraining and self-supervised methods such as MAE~\cite{he2022masked}, the DINO series~\cite{caron2021emerging,oquab2024dinov2,simeoni2025dinov3}, and BEiT~\cite{baobeit}. Common downstream tasks include image classification~\cite{dosovitskiy2020image}, detection~\cite{li2022exploring}, segmentation~\cite{xie2021segformer,zhou2026mrm,zhou2025guidance}, and pose estimation~\cite{xu2022vitpose}.

For dense prediction, models such as ViTDet \cite{li2022exploring}, SegFormer \cite{xie2021segformer}, Mask2Former \cite{cheng2022masked}, and ViTPose and ViTPose++ \cite{xu2022vitpose, xu2023vitpose++} highlight the effectiveness of reusing pretrained ViT representations, often surpassing complex architectures built primarily for local feature modeling. In particular, ViTPose++ illustrates that simple designs built atop strong pretrained ViTs can outperform sophisticated task-specific modules, an insight that directly inspires the minimalist philosophy behind our framework.

The success of plain ViTs in dense prediction suggests that large-scale pretraining already equips these models with rich semantic and spatial representations. While most of the above tasks concern a single image, bi-temporal CD additionally requires relating observations acquired at different times. We investigate whether strong pretrained representations can also simplify cross-temporal modeling in CD.

\subsection{Parameter-Efficient Fine-Tuning and Modulation}
Approaches to parameter-efficient adaptation of large pretrained models include adapters~\cite{houlsby2019parameter,yin20255,li2026mica}, LoRA~\cite{hu2022lora}, prompt tuning~\cite{jia2022visual}, and FiLM-style modulation~\cite{perez2018film}. VLP-UDA uses residual sparse training to reduce per-task storage by retaining only sufficiently large weight changes relative to a shared pretrained model~\cite{zhou2024vlpuda}. In computer vision, conditional modulation has been applied to style transfer \cite{huang2017arbitrary} and to spatial–semantic alignment tasks \cite{dumoulin2017learned}. Recent transformer-based systems integrate conditioning mechanisms for detection and segmentation \cite{chenvision,xia2024vit}, although typically within more elaborate architectures.

We draw on the principle of feature-wise modulation to simplify task-specific feature learning in CD. While visual pretraining provides rich semantic and spatial representations, change annotations specify which visual differences are relevant to the task. We therefore use bi-temporal change masks to train a shared modulation mechanism that adapts frozen ViT features independently for each image.

\section{Methods}

\subsection{Overview of the ViT4CD Framework}

Given two images $t^1,t^2\in\mathbb{R}^{3\times H\times W}$ of the same scene acquired at different times, bi-temporal CD aims to predict a binary mask $y\in\{0,1\}^{H\times W}$ indicating where changes of interest have occurred. ViT4CD uses image-conditioned modulation to simplify task-specific feature learning and convolutional differencing to simplify cross-temporal modeling.

As illustrated in Fig.~\ref{pipeline}(a), a shared frozen ViT~\cite{dosovitskiy2020image} processes the two images independently. For each image, we construct a feature pyramid from four transformer blocks. The resulting feature maps $\tilde{f}_i^1$ and $\tilde{f}_i^2$ at level $i$ have the same resolution, ranging from $1/4$ of the input resolution at level~1 to $1/32$ at level~4.

A lightweight condition encoder extracts multi-scale cues from each image. At each level, a residual head refines these cues to produce the gains and biases that modulate the corresponding ViT features. The two images share the condition encoder and refinement heads.

The difference module then combines the two modulated feature maps with their absolute difference to produce a change response $f_i^d$ at each scale. An FPN-style decoder~\cite{lin2017feature} fuses these responses from coarse to fine. A prediction head restores the input resolution and produces two logits per pixel.

\subsection{Multi-scale Plain ViT Backbone}

Plain ViTs pretrained on large image collections have proved effective for dense prediction~\cite{li2022exploring,xu2022vitpose}. Freezing the transformer blocks eliminates the need to compute gradients or store optimizer states for their parameters.

ViTDet~\cite{li2022exploring} constructs a feature pyramid from the final ViT feature map. In our CD experiments, using features from multiple depths improves F1 and IoU over using the final block alone on all three benchmarks in Table~\ref{tab:component_ablation}.

As shown in Fig.~\ref{pipeline}(b), we extract patch tokens from four evenly spaced transformer blocks and reshape them into feature maps $f_1,\ldots,f_4$ in order of increasing depth. All four maps have a spatial resolution of $H/16\times W/16$. We project each map to 128 channels and adjust its resolution to construct the corresponding pyramid level:
\begin{eqnarray}
    \label{eq:pyramid_coarse}
\begin{aligned}
	\tilde{f}_{4} = \Psi(\mathrm{MaxPool}(\mathrm{Conv}_{1\times1}(f_4))),
\end{aligned}
\end{eqnarray}
\begin{eqnarray}
\begin{aligned}
	\tilde{f}_{3} = \Psi(\mathrm{Conv}_{1\times1}(f_3)),
\end{aligned}
\end{eqnarray}
\begin{eqnarray}
\begin{aligned}
	\tilde{f}_{2} = \Psi(\mathrm{DeConv}_{2\times2}(\mathrm{Conv}_{1\times1}(f_2))),
\end{aligned}
\end{eqnarray}
\begin{eqnarray}
    \label{eq:pyramid_fine}
\begin{aligned}
	\tilde{f}_{1} = \Psi(\mathrm{DeConv}^{\times 2}_{2\times2}(\mathrm{Conv}_{1\times1}(f_1))).
\end{aligned}
\end{eqnarray}

Here, the initial $1\times1$ projection includes layer normalization and GELU. Each $2\times2$ transposed convolution doubles the spatial resolution, and max pooling halves it. At the finest level, we apply layer normalization and GELU between the two transposed convolutions. The refinement block $\Psi(\cdot)$ consists of a $1\times1$ convolution, layer normalization, GELU, and a $3\times3$ convolution. Each level has its own parameters.

\subsection{Image-Conditioned Feature Modulation}

To learn task-specific features while keeping the ViT frozen, we train the modulation mechanism with change masks defined over image pairs. For each observation, the mechanism generates gains and biases using only that image. We omit the time index below because both observations undergo the same operations.

The shared condition encoder $E_c$ is a four-stage CNN inspired by the spatial prior module in ViT-Adapter~\cite{chenvision} (Fig.~\ref{pipeline}(c)). Its four stages contain $[3,1,1,1]$ convolutions, respectively. Each $3\times3$ convolution is followed by batch normalization and ReLU. The first stage uses 64 channels and convolution strides of 2, 1, and 1, followed by $3\times3$ max pooling with stride 2. This yields a feature map at $1/4$ of the input resolution. Each subsequent stage halves the spatial resolution with a single stride-2 convolution and uses 128 channels.

A separate $1\times1$ convolution projects the output of each stage to $2C_i$ channels. For an input image $t$, the resulting conditioning tensors are
\begin{equation}
    \label{eq:condition_encoder}
    (c_1, c_2, c_3, c_4) = E_c(t),
\end{equation}
where $c_i \in \mathbb{R}^{2C_i\times H_i\times W_i}$ matches the spatial resolution of $\tilde{f}_i$. With $C_i=128$, each $c_i$ has 256 channels.

At each scale, a residual head refines the conditioning tensor $c_i$ as follows.
\begin{equation}
    \label{eq:condition_refinement}
	c_i' = c_i + U_i\bigl(\mathrm{GELU}(\mathrm{LN}(D_i(c_i)))\bigr),
\end{equation}
where $D_i$ and $U_i$ are $1\times1$ convolutions that project the condition to 32 channels and back to $2C_i$ channels, respectively, and $\mathrm{LN}$ denotes layer normalization. The final projection $U_i$ is zero-initialized, so training starts with $c_i'=c_i$. At a given scale, both images use the same refinement head.

Following the principle of feature-wise modulation in FiLM~\cite{perez2018film}, we split $c_i'$ along the channel dimension to obtain spatially varying gain and bias maps:
\begin{equation}
	\gamma_i,\, \beta_i = \mathrm{Chunk}(c_i'), \qquad
	\gamma_i, \beta_i \in \mathbb{R}^{C_i\times H_i\times W_i},
\end{equation}
where $C_i$ matches the channel dimension of the corresponding feature map
$\tilde{f}_i \in \mathbb{R}^{C_i \times H_i \times W_i}$. We multiply the ViT features by the rectified gain and add the bias after channel projection. The modulated feature is
\begin{equation}
    \label{eq:modulation}
	\hat{f}_i = Q_i\bigl(\rho(P_i(\rho(\gamma_i) \odot \tilde{f}_i) + \beta_i)\bigr),
\end{equation}
where $\odot$ denotes the Hadamard product, $\rho$ denotes ReLU, and $P_i$ and $Q_i$ are $1\times1$ convolutions.

\subsection{Cross-Temporal Differencing and Decoding}

At each scale $i$, the difference module in Fig.~\ref{pipeline}(d) compares the two conditioned feature maps $\hat{f}_i^1$ and $\hat{f}_i^2$. We retain both maps alongside their element-wise absolute difference so that the module can interpret a discrepancy in the context of the two observations. The change response is
\begin{equation}
    f_i^d = \Phi\!\left([\hat{f}_i^1,\hat{f}_i^2,|\hat{f}_i^1-\hat{f}_i^2|]\right),
    \label{eq:diff_inputs}
\end{equation}
where brackets denote channel concatenation. The two-layer block $\Phi(\cdot)$ first reduces the concatenated features from 384 to 128 channels with a $1\times1$ convolution, then aggregates local information with a $3\times3$ convolution. Each convolution is followed by batch normalization and ReLU. The four scales use separate weights.

The FPN-style decoder~\cite{lin2017feature} in Fig.~\ref{pipeline}(e) projects each response to a common width using a $1\times1$ convolution $L_i$. We initialize $h_4=L_4(f_4^d)$ at the coarsest scale. Proceeding from coarse to fine ($i=3,2,1$), we add the bilinearly upsampled output of the preceding level to the lateral projection,
\begin{equation}
    \label{eq:decoder_fusion}
    m_i = L_i(f_i^d) + \mathrm{Up}_{2\times}(h_{i+1}),
\end{equation}
and refine the sum with a $3\times3$ convolutional block $R_i$,
\begin{equation}
    \label{eq:decoder_refinement}
    h_i = R_i(m_i).
\end{equation}
The prediction head restores the input resolution using two stride-2 transposed convolutional blocks, denoted by $U^{(1)}$ and $U^{(2)}$. A final $3\times3$ convolution produces two logits per pixel,
\begin{equation}
    z_{\mathrm{out}} = \mathrm{Conv}_{3\times3}\!\left(U^{(2)}(U^{(1)}(h_1))\right).
\end{equation}

\subsection{Training Objective}
We supervise the final prediction and four auxiliary predictions using the same binary change mask $y$. Each auxiliary head uses a $1\times1$ convolution to produce two logits per pixel at one decoder pyramid level, then bilinearly upsamples the logits to the input resolution. For any prediction $z$, let $p_u(k)$ be the softmax probability of class $k\in\{0,1\}$ at pixel $u$. We compute the cross-entropy over the set of labeled pixels $\Omega$ as
\begin{equation}
    \mathcal{L}_{\mathrm{CE}}(z,y) = -\frac{1}{|\Omega|}\sum_{u\in\Omega}\log p_u(y_u).
    \label{eq:training_ce}
\end{equation}
We combine the losses for the final logits $z_{\mathrm{out}}$ and the auxiliary logits $\{z_i\}_{i=1}^4$ by giving each auxiliary loss half the weight of the final loss.
\begin{equation}
    \mathcal{L} = \mathcal{L}_{\mathrm{CE}}(z_{\mathrm{out}},y)
    + \tfrac{1}{2}\sum_{i=1}^{4}\mathcal{L}_{\mathrm{CE}}(z_i,y).
    \label{eq:training_objective}
\end{equation}
At inference, we assign each pixel the class with the higher score in $z_{\mathrm{out}}$.

\section{Experiments}
\setlength{\dblfloatsep}{8pt plus 1pt minus 1pt}
\setlength{\dbltextfloatsep}{12pt plus 1pt minus 1pt}

\begin{table*}[!t]
	\centering
	\caption{Remote sensing CD accuracy (\%) and efficiency. For $256\times256$ inputs, we report forward FLOPs per image pair and peak training memory per batch of 16 pairs. \textcolor{red}{Red} and \textcolor{blue}{blue} mark the best and second-best accuracy values in each column.}
	\label{tab:remote_comparison}
	\footnotesize
	\setlength{\tabcolsep}{1.6pt}
	\begin{tabular*}{\textwidth}{@{\extracolsep{\fill}}l*{16}{c}@{}}
		\toprule
		& \multicolumn{4}{c}{LEVIR-CD~\cite{chen2020spatial}} & \multicolumn{4}{c}{SYSU-CD~\cite{shi2021deeply}} & \multicolumn{4}{c}{WHU-CD~\cite{ji2018fully}} & \multicolumn{4}{c}{Efficiency} \\
		\cmidrule(lr){2-5}\cmidrule(lr){6-9}\cmidrule(lr){10-13}\cmidrule(l){14-17}
		Method & F1 & IoU & Pre. & Rec. & F1 & IoU & Pre. & Rec. & F1 & IoU & Pre. & Rec. & \makecell{Trainable\\Params (M)} & \makecell{Total\\Params (M)} & \makecell{FLOPs\\(G)} & \makecell{Peak Mem.\\(GiB)} \\
		\midrule
		BIT \cite{chen2021remote} & 90.03 & 81.87 & 92.07 & 88.08 & 78.73 & 64.93 & 76.88 & 80.68 & 91.90 & 85.01 & 91.84 & 91.95 & 2.99 & 2.99 & 17.38 & 3.19 \\
		ChangeFormer-b1 \cite{bandara2022transformer} & 88.83 & 79.90 & 90.68 & 87.04 & 78.01 & 63.95 & 77.29 & 78.75 & 90.30 & 82.32 & 93.73 & 87.11 & 13.94 & 13.94 & 11.55 & 3.81 \\
		P2V-CD \cite{lin2023p2v} & 90.93 & 83.37 & 92.29 & 89.62 & 77.69 & 63.52 & 74.32 & 81.38 & 92.53 & 86.09 & 95.19 & 90.01 & 5.42 & 5.42 & 65.42 & 10.07 \\
		BiFA \cite{zhang2024bifa} & 90.69 & 82.96 & 91.52 & 89.86 & 84.12 & 72.59 & 86.98 & 81.44 & 94.37 & 89.34 & 95.15 & 93.60 & 9.87 & 9.87 & 105.82 & 18.05 \\
		ChangeViT \cite{zhu2024changevit} & 91.82 & 84.88 & 92.36 & 91.29 & 82.01 & 69.51 & 82.34 & 81.69 & 94.87 & 90.24 & 95.80 & 93.96 & 41.15 & 41.15 & 85.44 & 18.57 \\
		ChangeGCC-B \cite{yang2026changegcc} & 92.06 & 85.28 & 92.87 & 91.25 & 80.98 & 68.03 & 83.76 & 78.37 & 94.71 & 89.95 & 96.17 & 93.30 & 13.60 & 13.60 & 52.38 & 24.32 \\
		CDMaskFormer \cite{ma2026cdmask} & 90.86 & 83.24 & 91.78 & 89.96 & 83.19 & 71.22 & 83.39 & \textcolor{blue}{82.99} & 90.21 & 82.17 & 88.07 & 92.45 & 33.52 & 33.52 & 26.42 & 9.24 \\
		\midrule
		ViT4CD-S (ours) & 91.90 & 85.02 & 92.26 & \textcolor{red}{91.55} & 83.85 & 72.19 & \textcolor{blue}{87.18} & 80.76 & 95.04 & 90.55 & \textcolor{red}{96.64} & 93.49 & 3.27 & 24.88 & 42.23 & 3.24 \\
		ViT4CD-B (ours) & \textcolor{blue}{92.33} & \textcolor{blue}{85.75} & \textcolor{red}{93.36} & 91.32 & \textcolor{blue}{84.64} & \textcolor{blue}{73.37} & 86.27 & \textcolor{red}{83.08} & \textcolor{blue}{95.28} & \textcolor{blue}{90.98} & 96.29 & \textcolor{blue}{94.28} & 3.47 & 89.13 & 111.75 & 3.53 \\
		ViT4CD-L (ours) & \textcolor{red}{92.34} & \textcolor{red}{85.77} & \textcolor{blue}{93.25} & \textcolor{blue}{91.45} & \textcolor{red}{84.91} & \textcolor{red}{73.78} & \textcolor{red}{88.62} & 81.51 & \textcolor{red}{95.41} & \textcolor{red}{91.22} & \textcolor{blue}{96.42} & \textcolor{red}{94.42} & 3.60 & 306.70 & 347.06 & 4.37 \\
		\bottomrule
	\end{tabular*}
\end{table*}

\begin{table*}[!t]
	\centering
	\caption{Street-scene CD accuracy (\%) and efficiency. For $512\times512$ inputs, we report forward FLOPs per image pair and peak training memory per batch of 8 pairs. \textcolor{red}{Red} and \textcolor{blue}{blue} mark the best and second-best accuracy values in each column.}
	\label{tab:street_scene_comparison}
	\footnotesize
	\setlength{\tabcolsep}{2pt}
	\begin{tabular*}{\textwidth}{@{\extracolsep{\fill}}l*{12}{c}@{}}
		\toprule
		& \multicolumn{4}{c}{VL-CMU-CD~\cite{alcantarilla2016street}} & \multicolumn{4}{c}{PSCD~\cite{sakurada2020weakly}} & \multicolumn{4}{c}{Efficiency} \\
		\cmidrule(lr){2-5}\cmidrule(lr){6-9}\cmidrule(l){10-13}
		Method & F1 & IoU & Pre. & Rec. & F1 & IoU & Pre. & Rec. & \makecell{Trainable\\Params (M)} & \makecell{Total\\Params (M)} & \makecell{FLOPs\\(G)} & \makecell{Peak Mem.\\(GiB)} \\
		\midrule
		CSCDNet \cite{sakurada2020weakly} & 73.76 & 63.59 & 83.67 & 71.01 & 73.63 & 58.27 & 79.54 & 68.54 & 94.20 & 94.20 & 340.50 & 8.59 \\
		DR-TANet \cite{chen2021drtanet} & 60.54 & 50.94 & 80.51 & 56.52 & 70.40 & 54.32 & 78.09 & 64.09 & 33.39 & 33.39 & 56.12 & 14.23 \\
		C-3PO \cite{wang2023reduce} & 79.33 & 70.28 & 82.51 & 81.59 & 73.89 & 58.59 & 76.68 & 71.30 & 44.67 & 44.67 & 611.83 & 7.80 \\
		RobustSCD \cite{lin2025robustscd} & 79.48 & 68.94 & 76.96 & \textcolor{blue}{86.86} & 73.11 & 57.62 & 72.01 & 74.26 & 6.20 & 28.26 & 194.56 & 1.41 \\
		TERDNet \cite{yoon2026terdnet} & 81.86 & 72.53 & 81.10 & \textcolor{red}{88.45} & 75.11 & 60.14 & 76.33 & 73.93 & 12.30 & 101.97 & 586.58 & 3.41 \\
		\midrule
		ViT4CD-S (ours)                 & 80.56 & 70.84 & 83.92 & 82.12 & 78.51 & 64.62 & \textcolor{blue}{85.02} & 72.93 & 3.27 & 24.88 & 196.63 & 6.27 \\
		ViT4CD-B (ours)                 & \textcolor{blue}{83.82} & \textcolor{blue}{74.62} & \textcolor{blue}{85.20} & 86.03 & \textcolor{blue}{79.50} & \textcolor{blue}{65.97} & \textcolor{red}{85.17} & \textcolor{blue}{74.53} & 3.47 & 89.13 & 499.87 & 6.60 \\
		ViT4CD-L (ours)                 & \textcolor{red}{84.78} & \textcolor{red}{76.23} & \textcolor{red}{89.06} & 84.62 & \textcolor{red}{79.96} & \textcolor{red}{66.61} & 84.14 & \textcolor{red}{76.17} & 3.60 & 306.70 & 1524.72 & 7.48 \\
		\bottomrule
	\end{tabular*}
\end{table*}

\begin{figure*}[!t]
    \centering
    \includegraphics[width=0.93\textwidth]{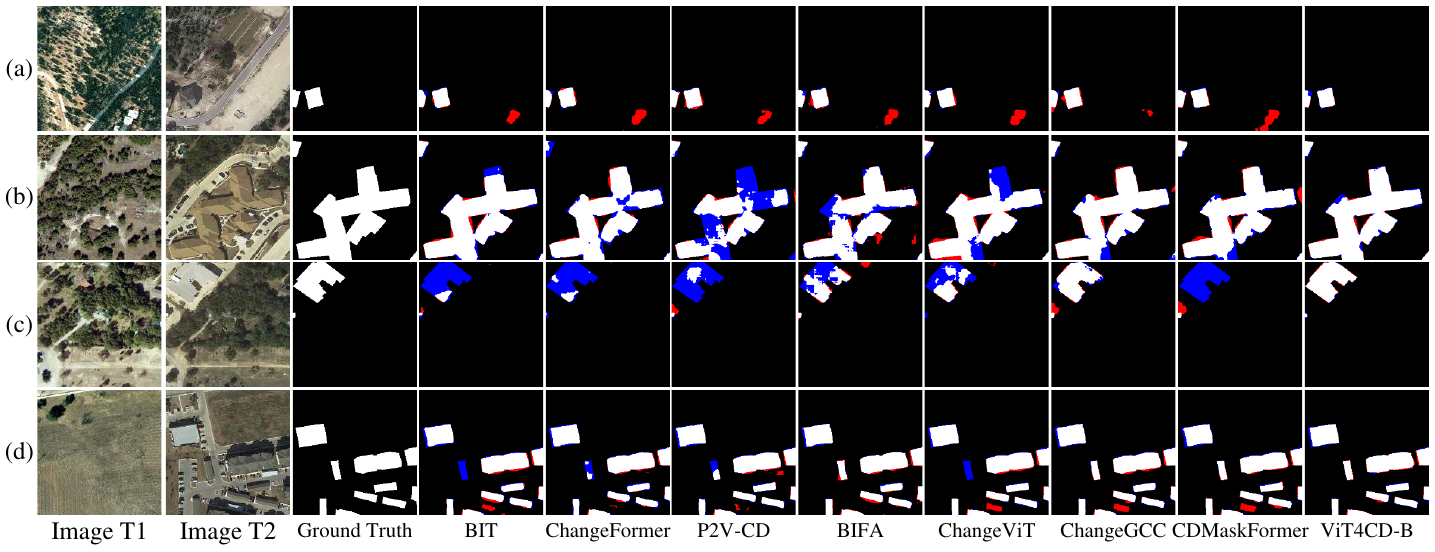}
    \caption{Qualitative comparison on LEVIR-CD~\cite{chen2020spatial}. Rows (a)--(d) show four different image pairs. In the prediction panels, white denotes correctly detected changes, black denotes correctly detected unchanged pixels, \textcolor{red}{red} denotes false positives, and \textcolor{blue}{blue} denotes false negatives.}
    \label{fig:qual_levir}
\end{figure*}

\begin{figure*}[!t]
    \centering
    \includegraphics[width=0.93\textwidth]{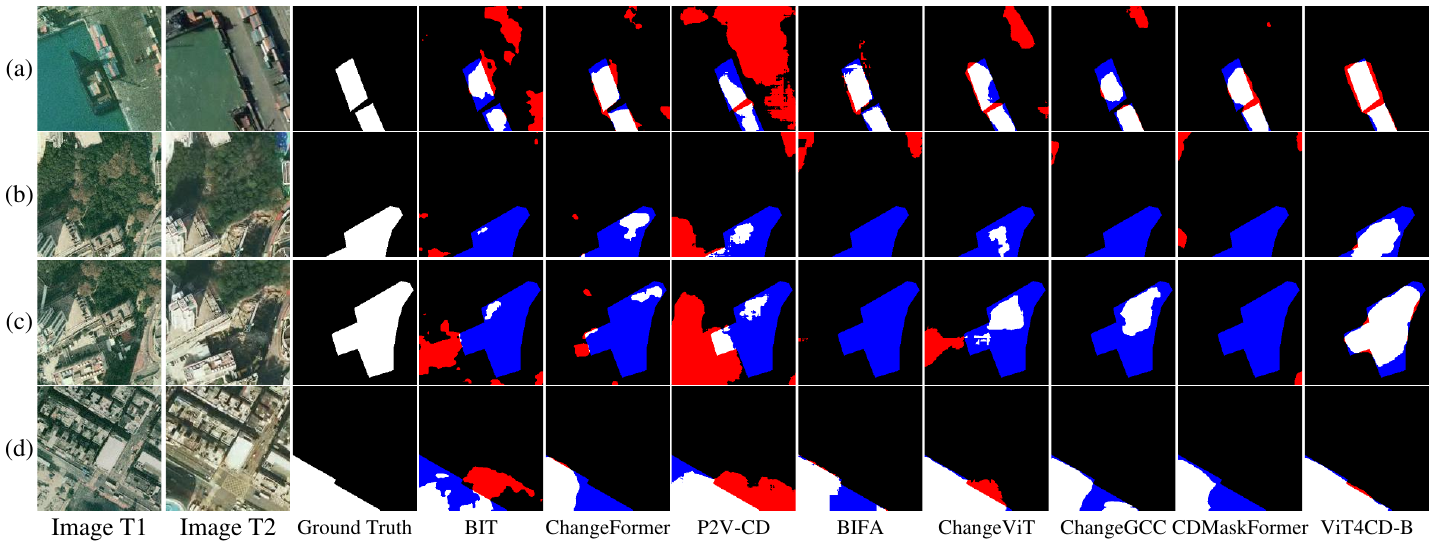}
    \caption{Qualitative comparison on SYSU-CD~\cite{shi2021deeply}. Rows (a)--(d) show four different image pairs. In the prediction panels, white denotes correctly detected changes, black denotes correctly detected unchanged pixels, \textcolor{red}{red} denotes false positives, and \textcolor{blue}{blue} denotes false negatives.}
    \label{fig:qual_sysu}
\end{figure*}

\begin{figure*}[t]
    \centering
    \includegraphics[width=0.93\textwidth]{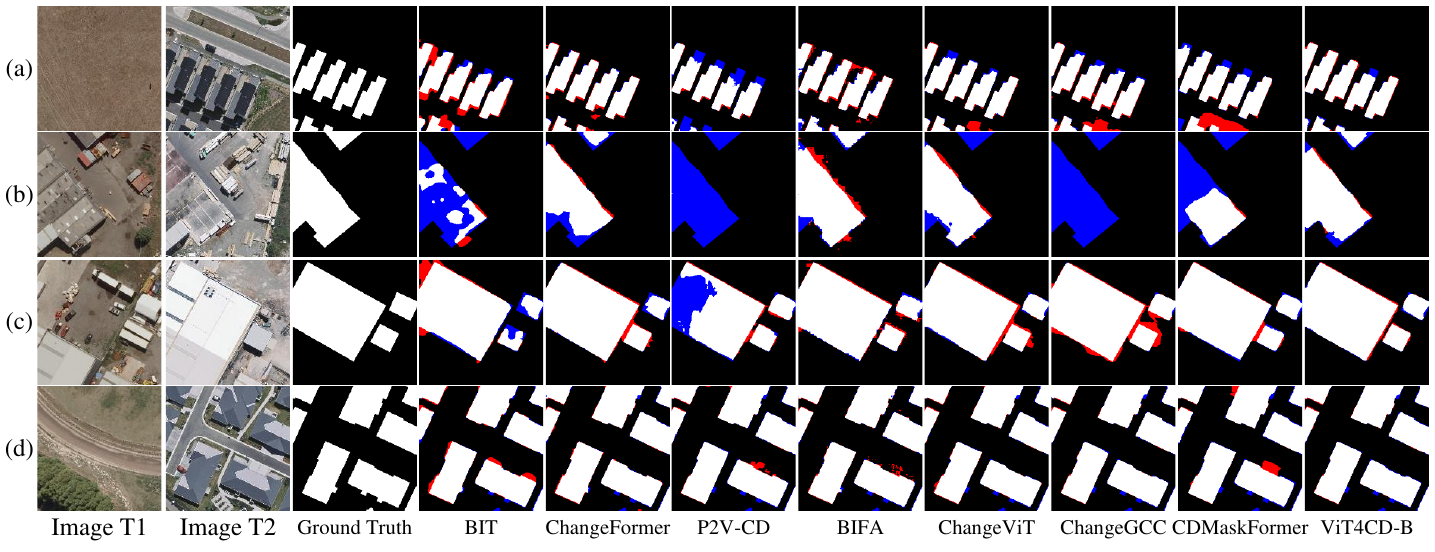}
    \caption{Qualitative comparison on WHU-CD~\cite{ji2018fully}. Rows (a)--(d) show four different image pairs. In the prediction panels, white denotes correctly detected changes, black denotes correctly detected unchanged pixels, \textcolor{red}{red} denotes false positives, and \textcolor{blue}{blue} denotes false negatives.}
    \label{fig:qual_whu}
\end{figure*}

\begin{figure*}[!t]
    \centering
    \includegraphics[width=0.93\textwidth]{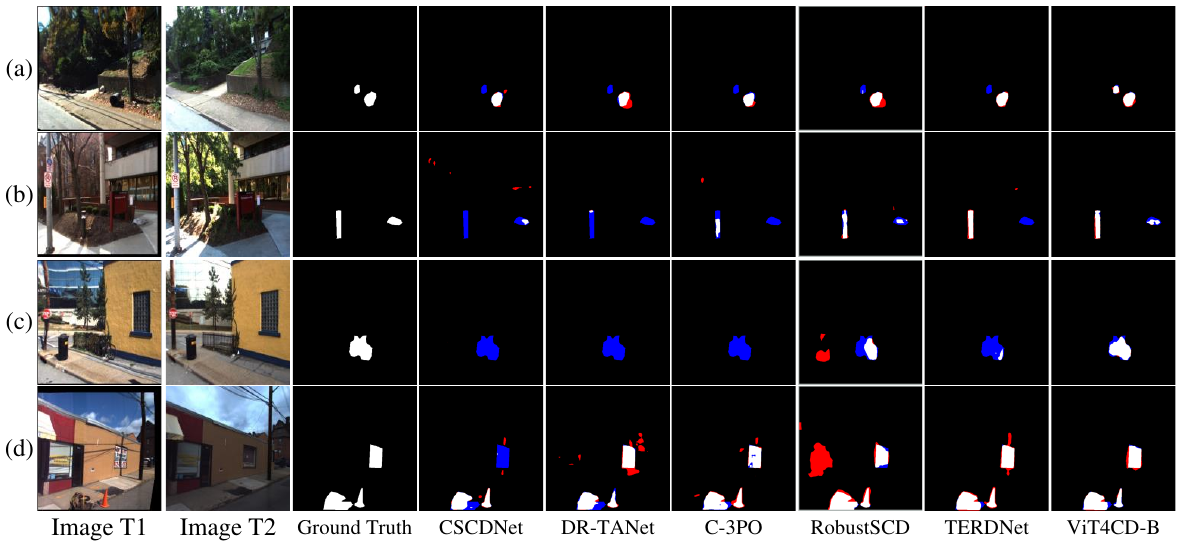}
    \caption{Qualitative comparison on VL-CMU-CD~\cite{alcantarilla2016street}. Rows (a)--(d) show four different image pairs. In the prediction panels, white denotes correctly detected changes, black denotes correctly detected unchanged pixels, \textcolor{red}{red} denotes false positives, and \textcolor{blue}{blue} denotes false negatives.}
    \label{fig:qual_vlcmu}
\end{figure*}

\begin{figure*}[!t]
    \centering
    \includegraphics[width=0.93\textwidth]{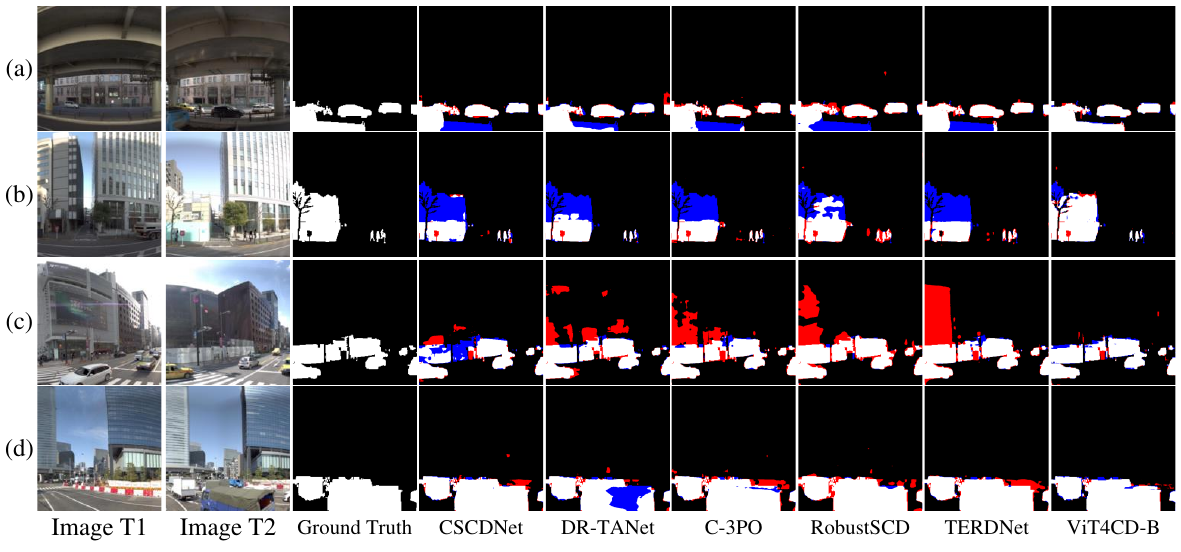}
    \caption{Qualitative comparison on PSCD~\cite{sakurada2020weakly}. Rows (a)--(d) show four different image pairs. In the prediction panels, white denotes correctly detected changes, black denotes correctly detected unchanged pixels, \textcolor{red}{red} denotes false positives, and \textcolor{blue}{blue} denotes false negatives.}
    \label{fig:qual_pscd}
\end{figure*}

\subsection{Implementation Details}
\label{sec:implementation}
We implement ViT4CD in PyTorch. ViT4CD-S, ViT4CD-B, and ViT4CD-L use the Small, Base, and Large variants of the frozen DINOv3 ViT~\cite{simeoni2025dinov3}, respectively. For all three variants, the projection $D_i$ in~\eqref{eq:condition_refinement} has 32 output channels. We train with AdamW~\cite{loshchilov2019decoupled} using $(\beta_1,\beta_2)=(0.9,0.999)$ and a weight decay of 0.01 for the non-bias parameters. The learning rate decays linearly by epoch.

For LEVIR-CD, SYSU-CD, and WHU-CD, the initial learning rate is $3\times10^{-4}$, the input size is $256\times256$, and the batch size is 16 image pairs. We train for up to 200 epochs with random horizontal and vertical flips, scaling and cropping, Gaussian blur, and color jitter. On VL-CMU-CD and the Panoramic Semantic Change Detection (PSCD) dataset, we use $512\times512$ inputs, a batch size of 8, and an initial learning rate of $6\times10^{-4}$ for up to 100 epochs, with random horizontal flipping of the image pairs and masks.

We count two FLOPs per multiply--accumulate and profile each model in FP32 on an NVIDIA RTX 5090. We record peak allocated memory over three AdamW training steps. We profile RobustSCD~\cite{lin2025robustscd} with its standard $504\times504$ center crop.

\subsection{Datasets}
We evaluate ViT4CD on three remote sensing datasets (LEVIR-CD, SYSU-CD, and WHU-CD) and two street-scene datasets (VL-CMU-CD and PSCD). All five provide binary change masks at the pixel level.

\subsubsection{LEVIR-CD\texorpdfstring{~\cite{chen2020spatial}}{}}
The dataset contains 637 pairs of $1024\times1024$ Google Earth images from 20 regions in Texas, USA, at a ground sampling distance of 0.5~m. The images in each pair are 5--14 years apart. The masks label building construction and removal. We use $256\times256$ tiles, with 7,120 pairs for training, 1,024 for validation, and 2,048 for testing.

\subsubsection{SYSU-CD\texorpdfstring{~\cite{shi2021deeply}}{}}
The dataset contains 20,000 pairs of $256\times256$ aerial images acquired in Hong Kong between 2007 and 2014 at a ground sampling distance of 0.5~m. The annotations cover several types of change, including building construction, vegetation change, road expansion, and coastal development. We use 12,000 pairs for training, 4,000 for validation, and 4,000 for testing.

\subsubsection{WHU-CD\texorpdfstring{~\cite{ji2018fully}}{}}
Two aerial images acquired in 2012 and 2016 cover 20.5~km$^2$ in Christchurch, New Zealand. The masks delineate changes in building footprints during post-earthquake reconstruction. We use the $256\times256$ tiles distributed with BiFA~\cite{zhang2024bifa}, with 5,947 pairs for training, 743 for validation, and 744 for testing.

\subsubsection{VL-CMU-CD\texorpdfstring{~\cite{alcantarilla2016street}}{}}
Registered street-view image pairs from repeated drives in Pittsburgh, Pennsylvania, over one year are annotated for structural changes. We use $512\times512$ inputs and hold out ten scenes from the training split, yielding 3,200 training pairs and 133 validation pairs. We evaluate on the original 429 test pairs.

\subsubsection{PSCD\texorpdfstring{~\cite{sakurada2020weakly}}{}}
The dataset contains pairs of street-view panoramas. We use the panorama split and cropping protocol of RobustSCD~\cite{lin2025robustscd}, yielding 9,240 training, 1,155 validation, and 1,155 test pairs of $224\times224$ crops. To maintain a consistent input resolution across the two street-scene benchmarks, we resize each crop to $512\times512$. We use the change mask aligned to the second image.

\subsection{Evaluation Metrics}
We report precision (Pre.), recall (Rec.), IoU, and the F1 score for the change class. Let $\mathrm{TP}$, $\mathrm{FP}$, and $\mathrm{FN}$ denote the numbers of true-positive, false-positive, and false-negative change pixels, respectively. We compute the four metrics as follows.
\begin{align}
\mathrm{Pre.} &= \frac{\mathrm{TP}}{\mathrm{TP}+\mathrm{FP}}, \label{eq:cd_precision}\\
\mathrm{Rec.} &= \frac{\mathrm{TP}}{\mathrm{TP}+\mathrm{FN}}, \label{eq:cd_recall}\\
\mathrm{IoU} &= \frac{\mathrm{TP}}{\mathrm{TP}+\mathrm{FP}+\mathrm{FN}}, \label{eq:cd_iou}\\
\mathrm{F1} &= \frac{2\,\mathrm{Pre.}\,\mathrm{Rec.}}{\mathrm{Pre.}+\mathrm{Rec.}}. \label{eq:cd_f1}
\end{align}
For the remote sensing datasets and PSCD, we compute the metrics from pixel counts pooled over the test set. On VL-CMU-CD, we average each metric over the test image pairs, following the aggregation used by TERDNet~\cite{yoon2026terdnet} for F1.

\subsection{Comparison with Existing Methods}
We compare ViT4CD with seven remote sensing and five street-scene CD methods that differ in feature extraction and cross-temporal interaction (Tables~\ref{tab:remote_comparison} and~\ref{tab:street_scene_comparison}).

\begin{table}[!t]
    \centering
    \caption{Comparison of frozen backbones within the same ViT4CD architecture. Scores are percentages.}
    \label{tab:backbone_ablation}
    \footnotesize
    \setlength{\tabcolsep}{2.5pt}
    \begin{tabular*}{\columnwidth}{@{\extracolsep{\fill}}l*{6}{c}@{}}
        \toprule
        & \multicolumn{2}{c}{LEVIR-CD} & \multicolumn{2}{c}{SYSU-CD} & \multicolumn{2}{c}{VL-CMU-CD} \\
        \cmidrule(lr){2-3}\cmidrule(lr){4-5}\cmidrule(l){6-7}
        Frozen backbone & F1 & IoU & F1 & IoU & F1 & IoU \\
        \midrule
        Supervised ViT-B/16~\cite{steiner2022train} & 91.99 & 85.17 & 83.74 & 72.03 & 77.33 & 67.16 \\
        CLIP ViT-B/16~\cite{cherti2023reproducible} & 91.99 & 85.16 & 83.29 & 71.36 & 78.71 & 69.07 \\
        SAM ViT-B~\cite{kirillov2023segment} & 91.73 & 84.73 & 82.84 & 70.70 & 82.02 & 72.89 \\
        Pixio ViT-B/16~\cite{yang2026pixio} & 92.07 & 85.31 & 83.85 & 72.19 & 81.33 & 72.01 \\
        \midrule
        DINOv3 ViT-B/16~\cite{simeoni2025dinov3} & \textbf{92.33} & \textbf{85.75} & \textbf{84.64} & \textbf{73.37} & \textbf{83.82} & \textbf{74.62} \\
        \bottomrule
    \end{tabular*}
\end{table}

\subsubsection{Remote Sensing Change Detection}
ViT4CD-L and ViT4CD-B rank first and second, respectively, in both F1 and IoU on LEVIR-CD, SYSU-CD, and WHU-CD (Table~\ref{tab:remote_comparison}). The smallest variant, ViT4CD-S, achieves 95.04\% F1 and 90.55\% IoU on WHU-CD and remains competitive on LEVIR-CD and SYSU-CD.

The number of trainable parameters increases by only 0.33 million from ViT4CD-S to ViT4CD-L (Fig.~\ref{fig:accuracy_efficiency}(a)--(c)). At similar forward costs, ViT4CD-B uses fewer trainable parameters than BiFA~\cite{zhang2024bifa} (3.47 vs.\ 9.87 million) and less peak training memory (3.53 vs.\ 18.05~GiB).

On LEVIR-CD, ViT4CD-B recovers the changed building footprint near the upper-left edge in Fig.~\ref{fig:qual_levir}(c), where BIT~\cite{chen2021remote}, P2V-CD~\cite{lin2023p2v}, and CDMaskFormer~\cite{ma2026cdmask} miss much of the region. On SYSU-CD, it recovers more of the irregular changes next to wooded areas in Fig.~\ref{fig:qual_sysu}(b) and (c). On WHU-CD, it preserves gaps between adjacent buildings in Fig.~\ref{fig:qual_whu}(a) and (d).

\subsubsection{Street-Scene Change Detection}
ViT4CD-L leads in both F1 and IoU on the two street-scene benchmarks, with ViT4CD-B again ranking second (Table~\ref{tab:street_scene_comparison}). ViT4CD-B achieves 83.82\% F1 and 74.62\% IoU on VL-CMU-CD and 79.50\% F1 and 65.97\% IoU on PSCD. On PSCD, ViT4CD-S also outperforms TERDNet~\cite{yoon2026terdnet} by 3.40 percentage points in F1 and 4.48 points in IoU.

Scaling from ViT4CD-S to ViT4CD-L increases F1 by 4.22 percentage points on VL-CMU-CD and 1.45 points on PSCD (Fig.~\ref{fig:accuracy_efficiency}(d) and (e)). All three variants use at most 3.60 million trainable parameters, compared with 12.30 million for TERDNet.

Figure~\ref{fig:qual_vlcmu} compares the predicted change masks on VL-CMU-CD. ViT4CD-B detects both annotated regions in row (a), where the other methods miss one of them. It recovers most of the sidewalk change in row (c) and localizes the main changes on the storefront and near the bottom of the image in row (d).

On PSCD, ViT4CD-B recovers more of the annotated region on the left in Fig.~\ref{fig:qual_pscd}(b). It also reduces false positives in the upper-left region in Fig.~\ref{fig:qual_pscd}(c).

\begin{table*}[t]
    \centering
    \caption{Component ablations of ViT4CD-B. Checks and crosses indicate inclusion and omission, respectively. F1 and IoU are percentages.}
    \label{tab:component_ablation}
    \small
    \newcommand{\abyes}{\ding{51}}
    \newcommand{\abno}{\ensuremath{\boldsymbol{\times}}}
    \renewcommand{\arraystretch}{1.15}
    \setlength{\tabcolsep}{3pt}
    \begin{tabular*}{\textwidth}{@{\extracolsep{\fill}}*{10}{c}@{}}
        \toprule
        \multicolumn{4}{c}{Configuration} & \multicolumn{2}{c}{LEVIR-CD} & \multicolumn{2}{c}{SYSU-CD} & \multicolumn{2}{c}{VL-CMU-CD} \\
        \cmidrule(r){1-4}\cmidrule(lr){5-6}\cmidrule(lr){7-8}\cmidrule(l){9-10}
        \makecell{Multi-depth\\features} & \makecell{Image-conditioned\\modulation} & \makecell{Absolute\\difference} & \makecell{FPN-style\\decoder} & F1 & IoU & F1 & IoU & F1 & IoU \\
        \midrule
        \abno & \abyes & \abyes & \abyes & 91.99 & 85.17 & 83.77 & 72.07 & 82.64 & 73.80 \\
        \abyes & \abno & \abyes & \abyes & 91.76 & 84.77 & 83.51 & 71.68 & 83.34 & 74.42 \\
        \abyes & \abyes & \abno & \abyes & 92.13 & 85.41 & 83.42 & 71.55 & 83.23 & 73.93 \\
        \abyes & \abyes & \abyes & \abno & 91.08 & 83.63 & 83.75 & 72.05 & 80.15 & 70.98 \\
        \midrule
        \abyes & \abyes & \abyes & \abyes & \textbf{92.33} & \textbf{85.75} & \textbf{84.64} & \textbf{73.37} & \textbf{83.82} & \textbf{74.62} \\
        \bottomrule
    \end{tabular*}
\end{table*}

\begin{table*}[!t]
\iflatexml\else\begin{minipage}[t]{\columnwidth}\fi
    \centering
    \caption{Backbone training and conditioning in ViT4CD-B. F1 and IoU are percentages.}
    \label{tab:training}
    \footnotesize
    \setlength{\tabcolsep}{1.3pt}
    \renewcommand{\arraystretch}{1.12}
    \begin{tabular*}{\columnwidth}{@{\extracolsep{\fill}}llccccc@{}}
        \toprule
        & & Trainable & \multicolumn{2}{c}{SYSU-CD} & \multicolumn{2}{c}{VL-CMU-CD}\\
        \cmidrule(lr){4-5}\cmidrule(l){6-7}
        ViT & Conditioning & Params (M) & F1 & IoU & F1 & IoU\\
        \midrule
        Tuned & Off & 88.35 & 83.02 & 70.97 & 80.57 & 71.53 \\
              & Full & 89.11 & 82.74 & 70.56 & 79.44 & 69.59 \\
        \midrule
        Frozen & Off & 2.71 & 83.51 & 71.68 & 83.34 & 74.42 \\
               & Image-independent input & 3.67/4.26$^{\dagger}$ & 83.36 & 71.47 & 83.27 & 74.40 \\
               & Gain only ($\gamma$) & 3.47 & 84.57 & 73.27 & 83.20 & 74.28 \\
               & Bias only ($\beta$) & 3.47 & 83.88 & 72.23 & 83.66 & 74.55 \\
               & \textbf{Full (ours)} & 3.47 & \textbf{84.64} & \textbf{73.37} & \textbf{83.82} & \textbf{74.62} \\
        \bottomrule
    \end{tabular*}
    \par\smallskip
    \iflatexml\else\begin{minipage}{\columnwidth}\fi
        \footnotesize
        $^{\dagger}$\,The learnable input matches the image dimensions ($3\times H\times W$). The model has 3.67M trainable parameters on SYSU-CD~\mbox{($256\times256$)} and 4.26M on VL-CMU-CD~\mbox{($512\times512$)}.
    \iflatexml\else\end{minipage}\fi
\iflatexml
\end{table*}
\begin{table*}
\else
\end{minipage}\hfill
\begin{minipage}[t]{\columnwidth}%
\fi
    \centering
    \caption{Condition source and encoder architecture in ViT4CD-B. Brackets indicate the number of $3\times3$ convolutions per stage. F1 and IoU are percentages.}
    \label{tab:condition_encoder}
    \footnotesize
    \setlength{\tabcolsep}{1.6pt}
    \renewcommand{\arraystretch}{1.12}
    \begin{tabular*}{\columnwidth}{@{\extracolsep{\fill}}lccccc@{}}
        \toprule
        & Trainable & \multicolumn{2}{c}{SYSU-CD} & \multicolumn{2}{c}{VL-CMU-CD} \\
        \cmidrule(lr){3-4}\cmidrule(l){5-6}
        Condition encoder & Params (M) & F1 & IoU & F1 & IoU\\
        \midrule
        ViT feature projection & 3.04 & 83.75 & 72.05 & 82.43 & 73.76 \\
        Plain ViT (4 blocks) & 3.67 & 83.85 & 72.20 & 83.19 & 74.37 \\
        \midrule
        CNN [1, 1, 1, 1] & 3.40 & 84.34 & 72.92 & 82.44 & 73.62 \\
        CNN [3, 2, 2, 2] & 3.91 & 83.52 & 71.70 & 83.23 & 74.24 \\
        CNN [3, 3, 3, 3] & 4.36 & 84.20 & 72.71 & 83.20 & 73.87 \\
        \midrule
        \textbf{CNN [3, 1, 1, 1] (ours)} & 3.47 & \textbf{84.64} & \textbf{73.37} & \textbf{83.82} & \textbf{74.62} \\
        \bottomrule
    \end{tabular*}
\iflatexml\else\end{minipage}\fi

\end{table*}

\begin{table*}[!t]
    \centering
    \caption{Cross-temporal modeling strategies in ViT4CD-B. CTI denotes cross-temporal interaction. F1 and IoU are percentages. We measure full-model costs with $256\times256$ image pairs. Forward FLOPs are per pair, counting two operations per multiply--accumulate. Peak allocated GPU memory is measured over three training steps with 16 pairs per batch.}
    \label{tab:temporal_comparison}
    \small
    \renewcommand{\arraystretch}{1.1}
    \setlength{\tabcolsep}{3pt}
    \begin{tabular*}{\textwidth}{@{\extracolsep{\fill}}l*{7}{c}@{}}
        \toprule
        & \multicolumn{2}{c}{SYSU-CD} & \multicolumn{2}{c}{VL-CMU-CD} & \multicolumn{3}{c}{Efficiency} \\
        \cmidrule(lr){2-3}\cmidrule(lr){4-5}\cmidrule(l){6-8}
        Modeling strategy & F1 & IoU & F1 & IoU & \makecell{Trainable\\Params (M)} & \makecell{FLOPs\\(G)} & \makecell{Peak Mem.\\(GiB)} \\
        \midrule
        Element-wise sum & 83.05 & 71.02 & 78.95 & 70.37 & \textbf{3.34} & \textbf{111.39} & \textbf{3.40} \\
        Absolute difference only & 83.37 & 71.48 & 81.33 & 73.02 & \textbf{3.34} & \textbf{111.39} & 3.44 \\
        Concatenation only & 83.42 & 71.55 & 83.23 & 73.93 & 3.41 & 111.57 & 3.44 \\
        \midrule
        Cross-attention (RobustSCD~\cite{lin2025robustscd}) & 82.96 & 70.88 & 81.56 & 72.59 & 5.45 & 135.42 & 4.98 \\
        CTI (ChangeGCC~\cite{yang2026changegcc}) & 82.22 & 69.80 & 83.45 & \textbf{74.62} & 5.26 & 119.27 & 4.29 \\
        \midrule
        \textbf{Simple differencing (ours)} & \textbf{84.64} & \textbf{73.37} & \textbf{83.82} & \textbf{74.62} & 3.47 & 111.75 & 3.53 \\
        \bottomrule
    \end{tabular*}
\end{table*}

\subsection{Ablation Study}
Unless otherwise noted, we use ViT4CD-B as in Section~\ref{sec:implementation}. The supplementary material covers ViT layer selection (Table~\ref{tab:s1}), the depth and kernel sizes of the difference module (Table~\ref{tab:s2}), and the channel widths of the condition encoder and decoder (Table~\ref{tab:s3}).

\subsubsection{Performance across Frozen ViT Backbones}
With each of the five frozen ViT backbones in Table~\ref{tab:backbone_ablation}, ViT4CD achieves over 91\% F1 on LEVIR-CD and over 82\% on SYSU-CD. Three backbones also yield over 81\% F1 on VL-CMU-CD. These results suggest that the same modulation and differencing design can be used with ViTs pretrained under different objectives.

\begin{figure}[!t]
    \centering
    \includegraphics[width=\columnwidth]{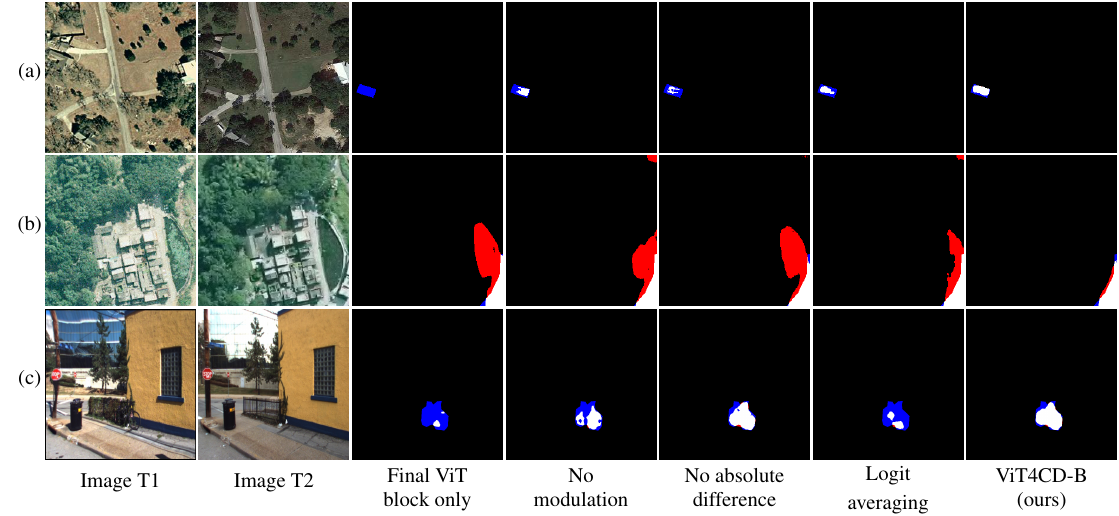}
    \caption{Qualitative comparison of the core component variants in Table~\ref{tab:component_ablation}. Rows (a), (b), and (c) show samples from LEVIR-CD, SYSU-CD, and VL-CMU-CD, respectively. In the prediction panels, white denotes correctly detected changes, black denotes correctly detected unchanged pixels, \textcolor{red}{red} denotes false positives, and \textcolor{blue}{blue} denotes false negatives.}
    \label{fig:qual_ablation}
\end{figure}

\subsubsection{Core Components}
We vary one design choice at a time (Table~\ref{tab:component_ablation}). Building the pyramid from ViT blocks 3, 6, 9, and 12 instead of the final block alone~\cite{li2022exploring} improves F1 by 0.34, 0.87, and 1.18 points on LEVIR-CD, SYSU-CD, and VL-CMU-CD, respectively, without adding parameters. Table~\ref{tab:s1} compares other layer selections.

Bypassing modulation lowers F1 by 0.57, 1.13, and 0.48 points. Omitting the absolute difference while retaining both feature maps and both convolutions in~\eqref{eq:diff_inputs} lowers F1 by 0.20, 1.22, and 0.59 points. Replacing the FPN-style decoder with logit averaging has the largest effect on VL-CMU-CD, where F1 falls from 83.82\% to 80.15\%.

In Fig.~\ref{fig:qual_ablation}(a) and (c), ViT4CD-B detects more of the annotated change than any of the four variants. In (b), it reduces false positives along the right edge of the image.

\subsubsection{Image-Conditioned Modulation}
We examine whether image-conditioned modulation can support task-specific feature learning with a frozen ViT (Table~\ref{tab:training}). We compare freezing and fully fine-tuning the ViT, each with and without modulation. For full fine-tuning, we lower the initial learning rate to $3\times10^{-5}$ to limit early updates to the pretrained weights. On both SYSU-CD and VL-CMU-CD, the frozen ViT with modulation achieves higher F1 and IoU than either fine-tuned variant while using 3.47 million trainable parameters compared with 88.35--89.11 million.

To isolate the contribution of image-specific cues, we replace the input image $t$ to the condition encoder in~\eqref{eq:condition_encoder} with a learnable three-channel tensor shared across samples and time points. The ViT still receives the original images. Using the image as the conditioning input improves F1 by 1.28 percentage points on SYSU-CD and 0.55 on VL-CMU-CD.

In~\eqref{eq:modulation}, we set $\beta_i=0$ to test the gain alone and $\gamma_i=1$ to test the bias alone. Of the two, the gain yields higher F1 on SYSU-CD and the bias on VL-CMU-CD. Combining them gives the highest F1 on both datasets. These results support image-conditioned modulation as a way to adapt pretrained features to CD while keeping the ViT frozen.

\subsubsection{Condition Encoder Design}
We first examine whether a separate condition encoder is necessary. In the ViT feature projection variant, we remove the CNN condition encoder and generate $c_i$ directly from the corresponding ViT feature map $\tilde{f}_i$ using a separate $1\times1$ convolution at each scale. The subsequent refinement and modulation operations remain unchanged. Using a separate CNN condition encoder improves F1 by 0.89 percentage points on SYSU-CD and 1.38 on VL-CMU-CD (Table~\ref{tab:condition_encoder}).

We also replace the CNN with a trainable plain ViT and resize the outputs of its four blocks to the corresponding pyramid levels. The CNN achieves higher F1 and IoU on both datasets with fewer trainable parameters. Within the CNN, increasing the depth of the first stage from one to three convolutions improves F1 on both datasets. Further deepening the later stages yields no additional gain.

Table~\ref{tab:s3} in the supplementary material compares condition encoder widths of 64, 128, and 256 channels. The default width of 128 channels yields the highest F1 on both datasets.

\begin{table}[!t]
    \centering
    \caption{Decoder architectures in ViT4CD-B. F1 and IoU are percentages. Trainable parameters and forward FLOPs follow the protocol in Table~\ref{tab:temporal_comparison}.}
    \label{tab:decoder}
    \footnotesize
    \setlength{\tabcolsep}{1.6pt}
    \renewcommand{\arraystretch}{1.12}
    \begin{tabular*}{\columnwidth}{@{\extracolsep{\fill}}lcccccc@{}}
        \toprule
        & Trainable & FLOPs & \multicolumn{2}{c}{SYSU-CD} & \multicolumn{2}{c}{VL-CMU-CD} \\
        \cmidrule(lr){4-5}\cmidrule(l){6-7}
        Decoder & Params (M) & (G) & F1 & IoU & F1 & IoU\\
        \midrule
        Logit averaging & 2.80 & 107.76 & 83.75 & 72.05 & 80.15 & 70.98 \\
        SegFormer-style~\cite{xie2021segformer} & 3.09 & 110.70 & 83.79 & 72.11 & 83.13 & 74.21 \\
        U-Net-style~\cite{unet2015} & 4.29 & 114.74 & 83.61 & 71.83 & 82.86 & 74.06 \\
        UPerHead-style~\cite{uper2018} & 4.85 & 116.67 & 84.36 & 72.95 & 82.95 & 74.02 \\
        \midrule
        \textbf{FPN-style}~\cite{lin2017feature} \textbf{(ours)} & 3.47 & 111.75 & \textbf{84.64} & \textbf{73.37} & \textbf{83.82} & \textbf{74.62} \\
        \bottomrule
    \end{tabular*}
\end{table}

\subsubsection{Cross-Temporal Modeling Strategies}
Combining both feature maps with their absolute difference yields higher F1 and IoU than using the sum, absolute difference, or concatenation alone (Table~\ref{tab:temporal_comparison}). The two convolutions in~\eqref{eq:diff_inputs} outperform either layer alone and a three-layer variant in F1 (Table~\ref{tab:s2}).

To assess the benefit of explicit cross-temporal interaction, we replace the difference module at all four scales with one of two alternatives. The first uses bidirectional cross-attention from RobustSCD~\cite{lin2025robustscd} and a $3\times3$ convolution on the concatenated outputs. The second uses the cross-temporal interaction (CTI) module of ChangeGCC~\cite{yang2026changegcc}, which exchanges channel and spatial weights across three blocks and sums the two output maps.

Simple differencing yields the highest F1 on both datasets. It also achieves the highest IoU on SYSU-CD and ties with CTI on VL-CMU-CD. Compared with either interaction module, it reduces the number of trainable parameters, forward FLOPs, and peak training memory. These results suggest that a direct comparison of image-conditioned ViT features can simplify cross-temporal modeling while maintaining accurate change localization.

\subsubsection{Effect of the FPN-Style Decoder}
For logit averaging (Fig.~\ref{fig:s1}), we bilinearly upsample the four auxiliary logit maps to input resolution and use their mean as $z_{\mathrm{out}}$ in~\eqref{eq:training_objective} and at inference.

The FPN-style decoder ranks first in F1 and IoU (Table~\ref{tab:decoder}, Figs.~\ref{fig:s1}--\ref{fig:s2}), improving F1 over logit averaging by 0.89 percentage points on SYSU-CD and 3.66 on VL-CMU-CD.

We also evaluate decoder widths of 64, 128, and 256 channels (Table~\ref{tab:s3} in the supplementary material). The decoder achieves the highest F1 on both datasets with 128 channels.

\FloatBarrier
\section{Conclusion}

In this work, we revisited how much task-specific learning is necessary for bi-temporal CD in the presence of strong pretrained ViTs. Our findings suggest that strong pretrained ViTs already provide much of the semantic and spatial information needed for change localization, thereby reducing the need for extensive task-specific feature learning and complex cross-temporal interaction. Building on this insight, ViT4CD combines a frozen ViT with lightweight image-conditioned modulation and simple convolutional differencing. Experiments across five remote sensing and street-scene benchmarks demonstrate the effectiveness of this design and its ability to benefit from increasingly powerful pretrained backbones.

More broadly, our study suggests that advances in general-purpose visual pretraining provide an opportunity to rethink the role of task-specific feature learning and cross-temporal interaction in CD. While visual pretraining captures rich information about scene content and spatial structure, change supervision specifies which visual differences are relevant to a particular task. This distinction opens up the possibility of largely decoupling general-purpose representation learning from task-specific change modeling, allowing CD to benefit directly from continued advances in visual pretraining. We hope that ViT4CD will serve as a simple, competitive, and scalable baseline for future research in this direction.

\iflatexml
\section*{Acknowledgment}
\vitcdfunding
\fi

\begingroup
\newcommand{\BIBdecl}{\linespread{0.97}\selectfont}
\IEEEtriggeratref{49}

\endgroup

\clearpage
\setcounter{section}{0}
\setcounter{figure}{0}
\setcounter{table}{0}
\renewcommand{\thesection}{\Alph{section}}
\renewcommand{\theHsection}{supp.\arabic{section}}
\renewcommand{\theHfigure}{supp.\arabic{figure}}
\renewcommand{\theHtable}{supp.\arabic{table}}
\renewcommand{\thefigure}{S\arabic{figure}}
\renewcommand{\thetable}{S\arabic{table}}

\iflatexml
\newenvironment{resulttable}[2]{\begin{table*}\centering\caption{#2}\label{tab:s#1}}{\end{table*}}
\else
\makeatletter
\newenvironment{resulttable}[2]{\par\smallskip\noindent\begin{minipage}{\columnwidth}\def\@captype{table}\centering\caption{#2}\label{tab:s#1}\footnotesize\renewcommand{\arraystretch}{1.08}}{\end{minipage}\par\smallskip}
\newenvironment{suppfigure}{\par\noindent\begin{minipage}{\textwidth}\def\@captype{figure}\centering}{\end{minipage}\par}
\makeatother
\fi
\newcommand{\tbl}[3]{\begin{resulttable}{#1}{#2}
\setlength{\tabcolsep}{2pt}\begin{tabular*}{\linewidth}{@{\extracolsep{\fill}}lccccc@{}}
\toprule
& Params & \multicolumn{2}{c}{SYSU-CD} & \multicolumn{2}{c}{VL-CMU-CD} \\
\cmidrule(lr){3-4}\cmidrule(l){5-6}
#3 & (M) & F1 & IoU & F1 & IoU\\
\midrule\csname supplementalrows#1\endcsname\bottomrule
\end{tabular*}\end{resulttable}}
\newcommand{\costtbl}[3]{\begin{resulttable}{#1}{#2}
\setlength{\tabcolsep}{1pt}\begin{tabular*}{\linewidth}{@{\extracolsep{\fill}}lcccccc@{}}
\toprule
& Params & FLOPs & \multicolumn{2}{c}{SYSU-CD} & \multicolumn{2}{c}{VL-CMU-CD} \\
\cmidrule(lr){4-5}\cmidrule(l){6-7}
#3 & (M) & (G) & F1 & IoU & F1 & IoU\\
\midrule\csname supplementalrows#1\endcsname\bottomrule
\end{tabular*}\end{resulttable}}
\expandafter\def\csname supplementalrows1\endcsname{%
Early (1, 2, 3, 4) & 3.47 & 82.00 & 69.50 & 76.33 & 66.03 \\
Middle (5, 6, 7, 8) & 3.47 & 82.93 & 70.83 & 81.66 & 72.02 \\
Late (9, 10, 11, 12) & 3.47 & 83.08 & 71.06 & 83.82 & 75.17 \\
Last (12, 12, 12, 12) & 3.47 & 83.77 & 72.07 & 82.64 & 73.80 \\
\midrule \textbf{Spaced (3, 6, 9, 12)} & 3.47 & 84.64 & 73.37 & 83.82 & 74.62 \\
}
\expandafter\def\csname supplementalrows2\endcsname{%
$1\times 1$ & 2.88 & 110.14 & 82.42 & 70.10 & 83.55 & 74.60 \\
$3\times 3$ & 4.45 & 114.42 & 83.41 & 71.54 & 83.01 & 74.44 \\
$1\times1\to3\times3\to3\times3$ & 4.06 & 113.35 & 84.08 & 72.53 & 83.65 & 74.94 \\
\midrule \textbf{$\mathbf{1\times1\to3\times3}$} & 3.47 & 111.75 & 84.64 & 73.37 & 83.82 & 74.62 \\
}
\expandafter\def\csname supplementalrows3\endcsname{%
Condition encoder 64 & 3.16 & 84.01 & 72.42 & 82.88 & 73.99 \\
Condition encoder 256 & 4.53 & 83.04 & 70.99 & 83.59 & 74.83 \\
Decoder 64 & 2.98 & 83.89 & 72.26 & 82.27 & 73.35 \\
Decoder 256 & 5.36 & 84.11 & 72.58 & 81.82 & 72.65 \\
\midrule \textbf{Default} 128 & 3.47 & 84.64 & 73.37 & 83.82 & 74.62 \\
}
\newcommand{\suppfigureone}{%
\includegraphics[width=\textwidth]{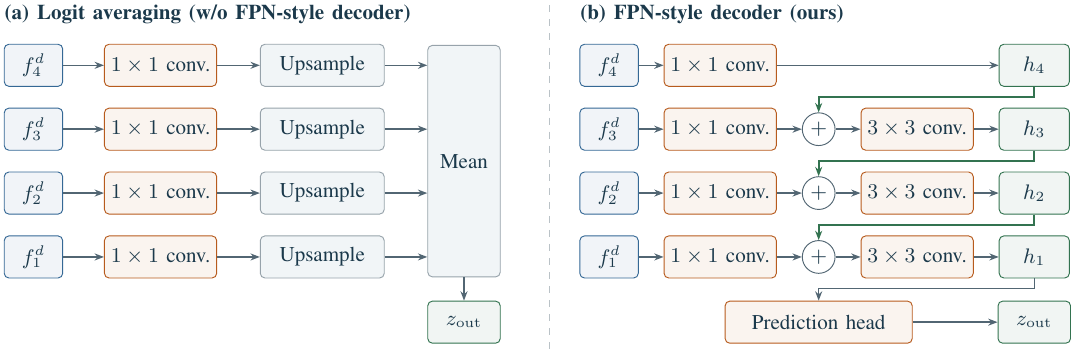}\par
\caption{Decoder ablation in Table~\ref{tab:component_ablation}. (a) We average the upsampled logits for each class. (b) We fuse features before classification. Green arrows indicate bilinear upsampling. Auxiliary supervision is omitted.}\label{fig:s1}}
\newcommand{\suppfiguretwo}{%
\includegraphics[width=\textwidth]{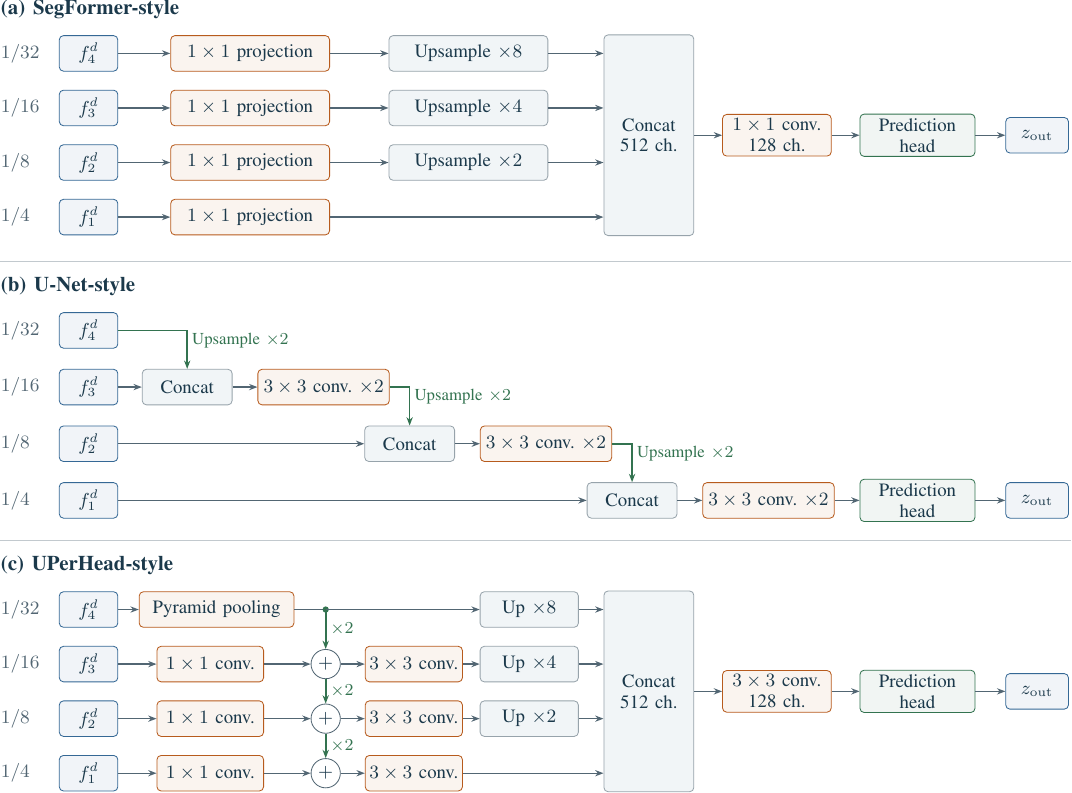}\par
\caption{Alternative decoders in Table~\ref{tab:decoder}. Each row starts with a 128-channel change response $f_i^d$. Green arrows and gray upsampling blocks use bilinear interpolation. Concat denotes channel concatenation and $+$ denotes element-wise addition. All three designs use the ViT4CD prediction head to map a 128-channel feature at $1/4$ resolution to full-resolution logits $z_{\mathrm{out}}$.}\label{fig:s2}}
\iflatexml
\section*{Supplementary Material for ViT4CD}
\begin{figure*}
\centering
\suppfigureone
\end{figure*}
\else
\raggedbottom
\twocolumn[{
\phantomsection
\pdfbookmark[0]{Supplementary Material}{supptitle}
\begin{center}
{\LARGE Supplementary Material for ViT4CD\par}
\vspace{5pt}
{\large A Simple Baseline for Change Detection with Frozen Vision Transformers\par}
\end{center}
\vspace{5pt}
\begin{suppfigure}\suppfigureone\end{suppfigure}\vspace{8pt}
}]
\fi
We study feature selection, temporal comparison, and decoding in ViT4CD-B with a frozen DINOv3 backbone~\cite{simeoni2025dinov3}. We report F1 and IoU (\%) over pooled pixels on SYSU-CD~\cite{shi2021deeply} and as per-pair means on VL-CMU-CD~\cite{alcantarilla2016street}. We count only trainable parameters and report forward FLOPs per $256\times256$ image pair, counting two operations per multiply--accumulate.

\section{Effect of the FPN-Style Decoder}
We compare averaging per-scale logits with fusing features before classification (Fig.~\ref{fig:s1}). Both designs use four auxiliary classifiers with the same loss weights. The FPN-style decoder~\cite{lin2017feature} improves F1 by 0.89 percentage points on SYSU-CD and 3.66 on VL-CMU-CD (Table~\ref{tab:decoder}).

\section{Feature Pyramid Construction}
All ViT blocks output features at $1/16$ resolution. Table~\ref{tab:s1} lists the blocks mapped to pyramid levels at $1/4$, $1/8$, $1/16$, and $1/32$ resolution, respectively.
\tbl{1}{Effect of ViT Layer Selection}{ViT blocks}
Evenly spaced blocks improve F1 over the final block alone~\cite{li2022exploring} on both datasets. They yield the highest F1 on SYSU-CD and perform comparably to the last four blocks on VL-CMU-CD.

\section{Difference Module Design}
We vary the number of convolutions and their kernel sizes while keeping the inputs fixed.
\costtbl{2}{Convolutions in the Difference Module}{Kernel sequence}
The two-layer design yields the highest F1 (Table~\ref{tab:s2}). The $1\times1$ projection reduces 384 channels to 128, saving 0.98M parameters over a single $3\times3$ layer. A second $3\times3$ layer increases cost without improving F1.

\section{Module Width}
We vary the width of either the condition encoder (stages 2--4) or the decoder pyramid. Stage 1 retains 64 channels. For each module, 128 channels yield the highest F1 on both datasets (Table~\ref{tab:s3}).
\tbl{3}{Effect of Channel Width}{Module and width}

\iflatexml
\begin{figure*}
\centering
\suppfiguretwo
\end{figure*}
\else
\twocolumn[{\begin{suppfigure}\suppfiguretwo\end{suppfigure}\vspace{9pt}}]
\fi

\section{Alternative Decoders}
We compare joint, progressive, and pooling-based fusion (Fig.~\ref{fig:s2}). The SegFormer-style decoder~\cite{xie2021segformer} aligns all four projected responses at $1/4$ resolution and fuses their concatenation with a $1\times1$ convolution.

The U-Net-style decoder~\cite{unet2015} concatenates each finer response with the upsampled coarser output. The first convolution reduces 256 channels to 128 and the second refines the result.

\iflatexml\else\newpage\fi
The UPerHead-style decoder~\cite{uper2018} pools $f_4^d$ into $1\times1$, $2\times2$, $3\times3$, and $6\times6$ grids. Each branch applies a $1\times1$ convolution and upsamples to the size of $f_4^d$. A $3\times3$ convolution fuses these outputs with $f_4^d$. After top-down addition, the decoder smooths the finer levels and fuses all scales at $1/4$ resolution.

The FPN-style decoder achieves the highest F1 and IoU on both datasets (Table~\ref{tab:decoder}).

\end{document}